\documentclass{article}

\usepackage{main}

\usepackage[utf8]{inputenc} 
\usepackage[T1]{fontenc}    
\usepackage{hyperref}       
\hypersetup{colorlinks=true, linkcolor=blue, citecolor=blue, urlcolor=blue}
\usepackage{url}            
\usepackage{booktabs}       
\usepackage{threeparttable} 
\usepackage{algorithm}      
\usepackage{algpseudocode}  
\usepackage{amsmath}
\usepackage{amsfonts}       
\usepackage{nicefrac}       
\usepackage{microtype}      
\usepackage{xcolor}         
\usepackage{graphicx}       
\graphicspath{{figures/}}

\title{Room-Mapping Robot: Comparing Frontier, RL\\and LLM Exploration}

\author{%
  Yan-Ru Ju \\
  Department of Computer Science, Duke University\\
  \texttt{yj265@duke.edu}
}

\begin{document}

\maketitle

\begin{abstract}
I build a low-cost robot car that explores a room by itself, maps it with a 2D LiDAR, and measures the air quality (volatile organic compounds, VOC) at points across the map.
On this system, I compare three ways of choosing where to explore: a frontier baseline, a reinforcement learning (RL) planner trained with Proximal Policy Optimization (PPO) in my own simulator, and a large language model (LLM) agent.
The RL planner explores faster than the frontier baseline both in simulation and in a real room, and also faster than the LLM agent in the real room.
Code is available at \url{https://github.com/SodiumJu/room-mapping-robot}.
\end{abstract}

\section{Introduction and Motivation}
\label{sec:intro}

Building a robot car has long been a childhood dream for many people, including myself.
Autonomous home robots such as robot vacuum cleaners are now common consumer products, which shows
that a robot that explores a room on its own is a realistic goal for a personal project.

\begin{figure}[h!]
  \centering
  \includegraphics[width=\linewidth]{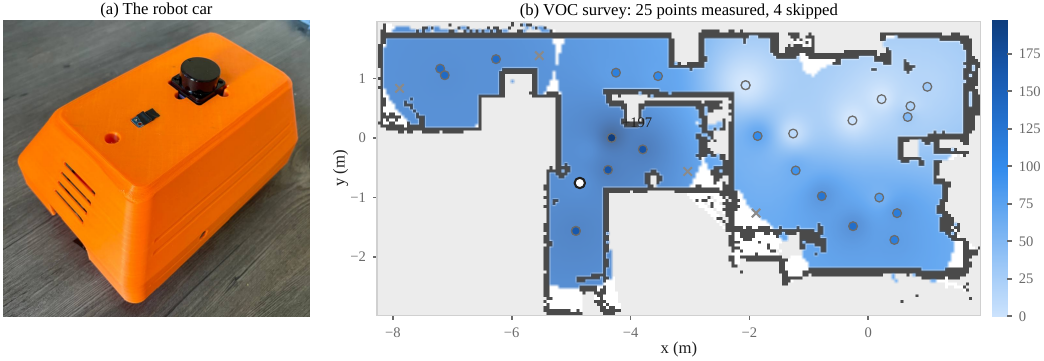}
  \caption{(a) The robot car, with the 2D LiDAR on top of its 3D-printed shell. (b) VOC survey of the test room after exploration. Dots are the measured points, colored by the
  VOC rise relative to the cleanest 10\,\% of the points (SGP40 raw ticks; darker = more VOCs); gray
  crosses are skipped points and the white circle is the start / reference point.}
  \label{fig:teaser}
\end{figure}

A second motivation is indoor air quality. My apartment was recently renovated, and when all the
windows are closed, a chemical smell is noticeable. My Dyson air purifier also detects elevated
volatile organic compound (VOC) levels. However, a single fixed sensor only measures the air at one
location. This led to the goal of this project: a robot that maps the room by itself and measures
the VOC level across the whole room (Figure~\ref{fig:teaser}).

In this report, I build such a robot and use it to compare three ways of choosing where to explore:
a frontier baseline, a reinforcement learning (RL) planner trained in simulation, and a large language model (LLM) agent. Section~\ref{sec:system}
describes the system, Section~\ref{sec:exploration_methods} the three methods and the VOC survey,
and Sections~\ref{sec:setup}--\ref{sec:results} the experiments in simulation and in a real room.

\section{Related Work and Background}
\label{sec:related}
\paragraph{Exploration.}
Frontier-based exploration \citep{yamauchi1997frontier} is the classic approach to autonomous
exploration. A frontier is the boundary between known free space and unexplored space in an
occupancy grid. The robot repeatedly drives to the nearest frontier, and the map grows until no
frontier is left. This simple greedy rule is still a common baseline, and my frontier baseline follows the same idea. Learning-based methods instead train a policy to decide where to explore.
Active Neural SLAM \citep{chaplot2020ans} splits exploration into modules: a learned simultaneous localization and mapping (SLAM) module
builds the map from camera images, a global policy trained with reinforcement learning selects a
long-term goal on the map, and a classical planner and a local policy drive the robot towards it.
Spatial action maps \citep{wu2020spatial} represent the action space as a dense image aligned with
the robot's overhead map. A fully convolutional network predicts a value for every pixel, and the robot moves to the selected location. 
My RL planner combines these two ideas: the policy outputs a
goal cell on a map-aligned grid, and a classical path planner drives the car there.

\paragraph{Mapping and robot software.}
SLAM Toolbox \citep{macenski2021slamtoolbox} is a 2D LiDAR SLAM package for ROS~2, built on Open
Karto. It matches each new scan against the recent scans to correct the odometry, stores the
robot poses in a pose graph, and adds loop-closure constraints when the robot revisits a place; the
graph is then optimized to give a consistent occupancy grid map. It also supports localization in a
saved map and lifelong mapping. ROS~2 \citep{macenski2022ros2} is the second generation of the Robot
Operating System. Programs run as nodes that exchange messages over topics, and the communication is
built on the Data Distribution Service (DDS) standard, with configurable quality of service. I use
SLAM Toolbox for mapping and localization, and ROS~2 to connect the car, the SLAM and the
exploration programs.

\section{System Design}
\label{sec:system}

\begin{figure}[t]
  \centering
  \includegraphics[width=\linewidth]{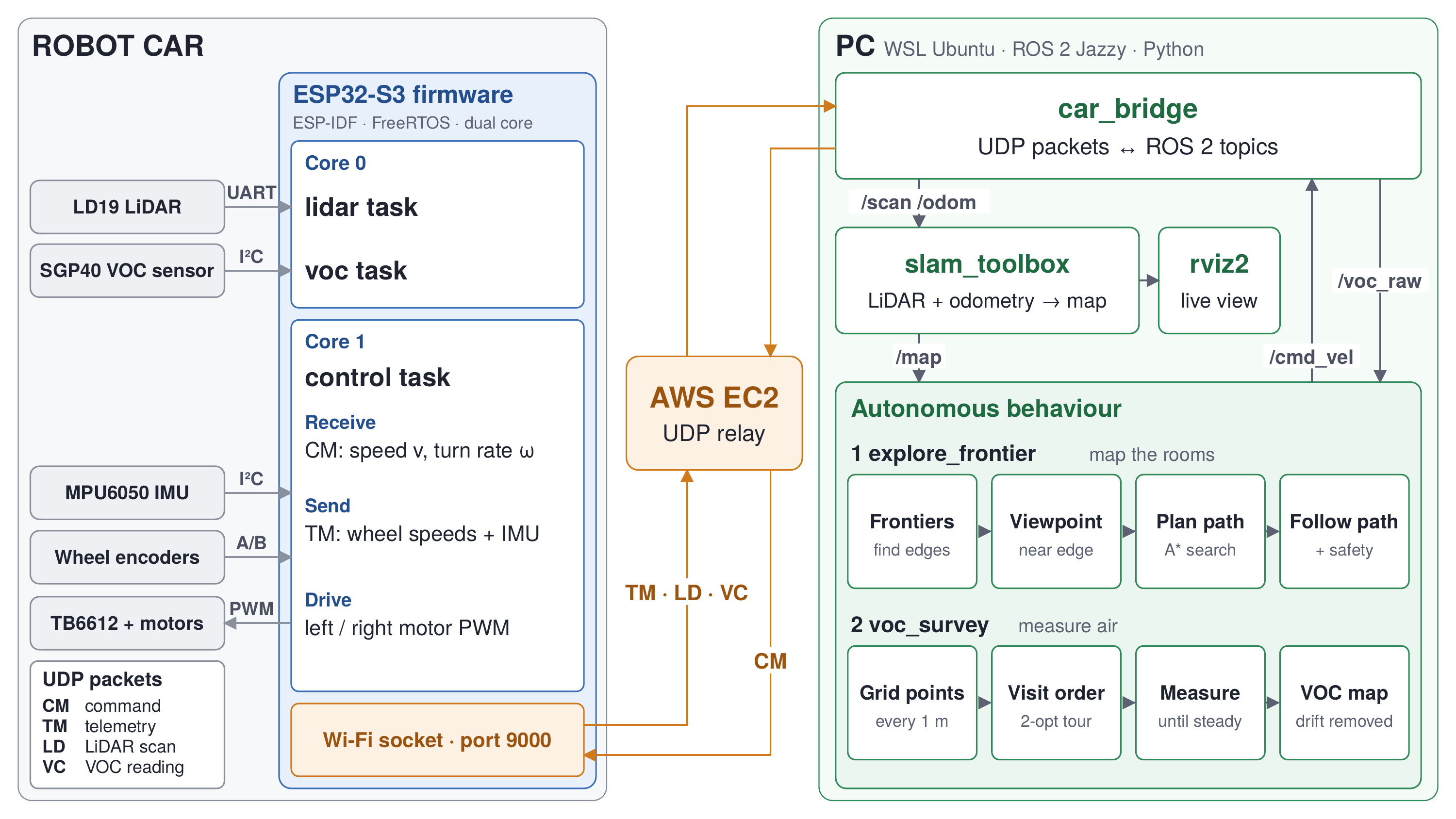}
  \caption{System overview. The ESP32-S3 firmware reads the sensors and drives the motors; the PC runs
  ROS~2 (\texttt{car\_bridge}, \texttt{slam\_toolbox} and the exploration programs). The car and the PC exchange UDP
  packets, either directly or through a relay on AWS EC2.}
  \label{fig:system}
\end{figure}

The system follows the rule ``the microcontroller (MCU) drives, the PC thinks'' (Figure~\ref{fig:system}). On the car,
the ESP32-S3 reads the LiDAR, inertial measurement unit (IMU), wheel encoders and VOC sensor, and streams their data to the PC as
UDP packets over Wi-Fi. On the PC, \texttt{car\_bridge} turns these packets into ROS~2 topics,
\texttt{slam\_toolbox} builds the map, and an exploration program decides where to go next. Its speed
commands travel back the same way, and the firmware turns them into motor PWM. Below, I describe the
hardware (Section~\ref{sec:hardware}), the firmware (Section~\ref{sec:firmware}) and the PC software
(Section~\ref{sec:pc_software}).

\subsection{Hardware}
\label{sec:hardware}
The robot uses an ESP32-S3 microcontroller and two 12\,V DC gear motors with Hall-effect encoders,
driven by a TB6612FNG motor driver. It carries an LDROBOT LD19 2D LiDAR (D500 kit) for mapping, an
MPU6050 IMU for the heading, and an SGP40 sensor for the VOC level. A 3S 18650 battery pack powers the
robot, and a 3D-printed middle deck holds the components.

\subsection{Firmware}
\label{sec:firmware}
The firmware is written in C with ESP-IDF v5.5 on FreeRTOS and runs three tasks. The \emph{control
task} (core~1, 50\,Hz) receives command packets (CM) with the forward speed $v$ and turn rate
$\omega$, converts them into wheel speeds, and sets the PWM with a feed-forward model,
$\mathrm{PWM} = 18\,\% + 82\,\% \cdot v_{\text{wheel}} / (0.62\,\text{m/s})$, where the 18\,\% offset
overcomes static friction. Speed changes are ramped for a smooth start, and the motors stop if no
command arrives for 500\,ms. The task also sends telemetry packets (TM) with the encoder counts and IMU
readings. On core~0, the \emph{LiDAR task} forwards CRC-checked LD19 packets (LD), and the \emph{VOC
task} sends the SGP40 reading once per second (VC). All packets are UDP over Wi-Fi. When the car and
the PC are on different networks, a small UDP relay on AWS EC2 forwards the packets between them.

\subsection{PC software}
\label{sec:pc_software}
The PC runs ROS~2 Jazzy on Ubuntu 24.04 (WSL).
\texttt{car\_bridge} sends \texttt{/cmd\_vel} to the car and publishes the odometry, the LiDAR scan (\texttt{/scan}) and the VOC signal (\texttt{/voc\_raw}).
The odometry uses the wheel encoders for distance and the IMU gyroscope for heading, since the wheels slip when turning on the spot. 
\texttt{slam\_toolbox} \citep{macenski2021slamtoolbox} combines the scans and the odometry into an occupancy grid map with 5\,cm cells, correcting drift by scan matching and loop closure. 
The exploration programs (Sections~\ref{sec:frontier}--\ref{sec:voc}) read this map and the robot pose, and send \texttt{/cmd\_vel} back to the car. 
I calibrated the odometry by driving 1\,m (wheel diameter) and turning three full rounds on the spot (gyroscope scale).

\section{Exploration Methods}
\label{sec:exploration_methods}

\subsection{Frontier baseline}
\label{sec:frontier}
The frontier baseline follows the classic frontier-based approach \citep{yamauchi1997frontier} (Algorithm~\ref{alg:frontier}).
A frontier cell is a known free cell next to an unknown cell. Frontier cells are grouped into connected edges, and edges shorter than 30\,cm are ignored as noise.
A breadth-first search from the robot gives the route distance to every reachable cell, and for each edge the nearest reachable cell becomes its candidate goal. Each candidate is scored by its route distance, plus a small penalty for turning around and minus a small bonus for a long edge, and the cheapest one is chosen.
The goal is kept until it is reached, its edge is fully explored, or it becomes unreachable;
goals without progress for 10\,s are given up. Exploration ends when no reachable frontier is left, and the car drives back to the start.

The path to the goal is planned with A* \citep{hart1968astar} on this occupancy grid map (Algorithm~\ref{alg:astar}).
Cells close to walls get a higher step cost, so the path stays in the middle of free space.
The grid path is then smoothed by replacing zig-zag segments with straight lines where they stay in free space, and it is re-planned every 4\,s on the newest map.
The car follows the path with pure-pursuit-style tracking \citep{coulter1992purepursuit} (35\,cm lookahead), while a LiDAR safety check every 0.1\,s stops or backs up the car if an obstacle is too close.

\begin{algorithm}[t]
  \caption{Frontier exploration}
  \label{alg:frontier}
  \begin{algorithmic}[1]
    \Require SLAM occupancy map $M$, robot pose $(x, y, \theta)$ in the map frame
    \State Turn $360^\circ$ on the spot so that SLAM sees all around
    \State $B \gets \emptyset$ \Comment{goals given up or visited}
    \State $g \gets \textsc{None}$
    \Loop \Comment{every 0.1\,s}
      \If{$g = \textsc{None}$ \textbf{or} 4\,s since the last plan}
        \State $P \gets$ free cells at least the robot radius away from walls
        \State $D \gets$ BFS distance from the robot cell over $P$
        \State $F \gets$ free cells next to an unknown cell, grouped into 8-connected edges
        \State Remove edges with fewer than 6 cells (30\,cm)
        \If{$g \neq \textsc{None}$ \textbf{and} the edge at $g$ is still open and reachable}
          \State keep $g$
        \Else
          \ForAll{edges $e \in F$}
            \State $c_e \gets$ reachable cell next to $e$ with the smallest $D$ (plus a cost near walls)
            \If{$c_e$ exists \textbf{and} $c_e$ is not within 0.4\,m of a goal in $B$}
              \State $\mathrm{cost}(e) \gets D(c_e) + 0.4\,\frac{|\Delta\theta(c_e)|}{\pi} - 0.3\,\min(|e|, 1.5\,\mathrm{m})$
            \EndIf
          \EndFor
          \State $g \gets c_{e^*}$ with $e^* = \arg\min_e \mathrm{cost}(e)$
        \EndIf
        \If{no goal is left}
          \State \textbf{break}
        \EndIf
        \State $\pi_g \gets \textsc{PathFinder}(P, \text{robot}, g)$ \Comment{Algorithm~\ref{alg:astar}}
      \EndIf
      \State Follow $\pi_g$ (pure pursuit, 35\,cm lookahead) if the LiDAR safety check passes
      \If{within 0.3\,m of $g$ \textbf{or} no progress for 10\,s}
        \State $B \gets B \cup \{g\}$, \quad $g \gets \textsc{None}$
      \EndIf
    \EndLoop
    \State Drive back to the start pose
  \end{algorithmic}
\end{algorithm}

\begin{algorithm}[t]
  \caption{\textsc{PathFinder}: A* search with a wall penalty and path smoothing}
  \label{alg:astar}
  \begin{algorithmic}[1]
    \Require passable cells $P$, start cell $s$, goal cell $t$
    \Statex \hspace{-\algorithmicindent} \textbf{Cost:} step length $\ell(n, m) \in \{1, \sqrt{2}\}$ (8 neighbors),
      wall penalty $w(m) \in [1, 5]$ (1 far from walls, 5 at the robot radius),
      heuristic $h(n)$ = octile grid distance to $t$, \ $f(n) = g(n) + h(n)$
    \State $g(s) \gets 0$; \ $g(n) \gets \infty$ for all other $n$
    \State $Q \gets \{s\}$ \Comment{priority queue ordered by $f$}
    \While{$Q \neq \emptyset$}
      \State $n \gets$ cell in $Q$ with the lowest $f(n)$; remove it from $Q$
      \If{$n = t$}
        \State \textbf{break}
      \EndIf
      \ForAll{8 neighbors $m \in P$ of $n$}
        \State $g' \gets g(n) + \ell(n, m)\, w(m)$
        \If{$g' < g(m)$}
          \State $g(m) \gets g'$, \ $\mathrm{parent}(m) \gets n$, \ add $m$ to $Q$ with $f(m) = g' + h(m)$
        \EndIf
      \EndFor
    \EndWhile
    \If{$g(t) = \infty$}
      \State \Return \textsc{Fail}
    \EndIf
    \State $p_0, \dots, p_K \gets$ follow $\mathrm{parent}$ from $t$ back to $s$, reversed
    \State $\pi \gets [p_0]$, \ $i \gets 0$ \Comment{smoothing}
    \While{$i < K$}
      \State $j \gets$ largest index $\le \min(K, i + 60)$ such that the straight line $p_i \to p_j$ stays in free space
      \State append $p_j$ to $\pi$, \ $i \gets j$
    \EndWhile
    \State \Return $\pi$ \Comment{re-planned every 4\,s on the newest map}
  \end{algorithmic}
\end{algorithm}

\subsection{RL planner}
\label{sec:rl}
In this section, I describe how I design the RL planner that explores a room. The main idea is a hierarchical split: the policy only decides \emph{where} to go next, and a classical path planner decides \emph{how} to get there.
This keeps the learning problem small, and the same driving code can be used in simulation and on the real car.

\paragraph{MDP formulation.}
The exploration can be formulated as a semi-Markov decision process (semi-MDP) \citep{sutton1999options},
because each decision takes a different amount of time to carry out.
The observation is a robot-centered, north-up map of $128 \times 128$ cells at 0.25\,m per cell (32\,m $\times$ 32\,m), built from the robot's own map.
It has five channels: walls, known free space, unknown space, the trail the robot has driven, and the cells the planner can reach.
Four scalars are added: $\sin\theta$ and $\cos\theta$ of the heading, the coverage $c$, and the elapsed time divided by the time limit.
An action is one cell of the $128 \times 128$ grid, which becomes the next goal. Only reachable cells are legal, and all other cells are masked out before the softmax.
After an action, the planner drives to the goal along the shortest path on the robot's map while a simulated LiDAR updates the map.
One RL step ends when the goal is reached or after at most 10\,s, and takes $\Delta t$ seconds.
Let $c$ and $c'$ be the coverage (the fraction of the true free space that has been observed) before
and after the step.
The reward is
\begin{equation}
  r = 0.01 \left( -\Delta t + k \left( \gamma^{\Delta t} c' - c \right) \right),
  \qquad k = 100, \quad \gamma = 0.995 \text{ per second}.
  \label{eq:reward}
\end{equation}
The $-\Delta t$ term asks the robot to finish as fast as possible.
The second term is potential-based reward shaping \citep{ng1999shaping} with potential $\Phi = k\,c$: it rewards new coverage at every step, so the learning signal is dense, but it does not change the optimal policy.
Because the steps have different lengths, the discount of a step is $\gamma^{\Delta t}$ instead of a fixed $\gamma$. An episode ends successfully when 95\,\% of the free space has been observed, and it is truncated at $120\,\text{s} + 8\,\text{s}$ per m$^2$ of free space.

\begin{figure}[t]
  \centering
  \includegraphics[width=\linewidth]{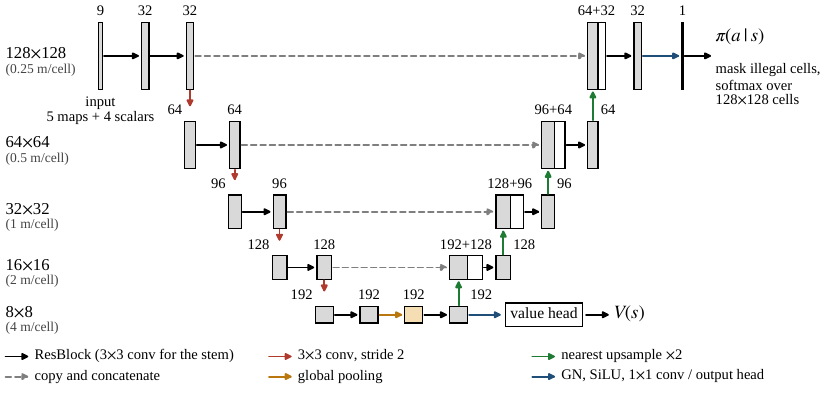}
  \caption{Policy and value network. The input stacks the 5 map channels and the 4 scalars
  (broadcast as constant planes). The policy head outputs one logit per map cell; illegal
  (unreachable) cells are masked before the softmax. Numbers above the bars are channel counts.}
  \label{fig:unet}
\end{figure}

\paragraph{Network.}
The policy and the value function share one U-Net \citep{ronneberger2015unet}
(Figure~\ref{fig:unet}).
The scalars are broadcast as four constant planes and stacked with the five map channels.
The encoder halves the resolution four times (128 to 8) with pre-activation residual blocks \citep{he2016resnet}.
At the $8 \times 8$ bottleneck, a global pooling layer \citep{wu2019katago} adds the mean and the maximum over the whole map back to every cell, so every cell can use information from the whole map.
The decoder upsamples back to $128 \times 128$ and concatenates the encoder features of the same size.
The policy head outputs one logit per cell.
The value head pools the bottleneck features, appends the scalars and outputs $V(s)$.
The network has about 3.5\,M parameters, so inference is cheap: on the real car it runs on the PC's CPU without a GPU, and it should also fit on a small embedded computer such as a Raspberry Pi.

\paragraph{Training with PPO.}
I train the network with Proximal Policy Optimization (PPO) \citep{schulman2017ppo}. The policy is updated by maximizing the
clipped objective
\begin{equation}
  L^{\text{clip}} = \mathbb{E}_t \left[ \min \left( \rho_t A_t,\;
  \operatorname{clip}(\rho_t, 1-\epsilon, 1+\epsilon)\, A_t \right) \right],
  \qquad \rho_t = \frac{\pi_\phi(a_t \mid s_t)}{\pi_{\phi_{\text{old}}}(a_t \mid s_t)},
\end{equation}
together with a value loss and an entropy bonus. The advantages are computed with generalized advantage estimation (GAE)
\citep{schulman2016gae}, using the discount of each step:
\begin{equation}
  \delta_t = r_t + \gamma^{\Delta t_t} V(s_{t+1}) - V(s_t), \qquad
  A_t = \delta_t + \gamma^{\Delta t_t} \lambda A_{t+1},
\end{equation}
and the value target is $A_t + V(s_t)$, with clip range $\epsilon = 0.2$ and $\lambda = 0.95$. Each update collects 64 steps from 32 parallel environments
(2{,}048 steps) and runs 4 epochs over minibatches of 64.
The full training settings are listed in Appendix~\ref{app:settings} (Table~\ref{tab:settings}).
At test time, the policy picks the most likely cell instead of sampling.

\paragraph{Simulator.}
Training needs millions of steps, so I wrote a fast 2D simulator.
A procedural generator
creates a new floor plan for every episode, in five layouts: single rooms, apartments, offices,
L-shaped homes and halls. Furniture is drawn the way a LiDAR about 10\,cm above the floor sees it:
solid blocks for beds, sofas and cabinets, and only the legs for tables and chairs. Every map is
checked so that the robot can reach all of its free space. The simulated LiDAR has 360 beams and a
range of 0.12--12\,m. I measured the real LD19 in the room and modeled its errors: beams are lost
more often at longer distances (about 10\,\% below 2\,m up to 60\,\% at 12\,m) and at steep angles,
some dark surfaces rarely return a beam, and the range noise grows with the distance. To reduce the
gap between simulation and the real car, these error rates are randomly changed by up to
$\pm 50\,\%$ in every episode (domain randomization \citep{tobin2017domain}). The map is built like
\texttt{slam\_toolbox}: a scan is only added after the robot has moved 0.15\,m, and turning on the spot does
not update the map, as I observed on the real car. The robot speed, the robot size and the path
planner use the same values as the frontier baseline.

\paragraph{Curriculum.}
Large offices are hard to learn from the start, so I use a curriculum \citep{bengio2009curriculum}.
Training starts with single rooms only. After 0.3\,M steps, apartments are added, and after 1\,M
steps all five layouts are used.

\paragraph{Deployment on the real car.}
On the car, the observation is built the same way from the live \texttt{slam\_toolbox} map. The policy picks a
goal every time the previous goal is reached, or after at most 10\,s.
The car drives to each goal with \textsc{PathFinder} (Algorithm~\ref{alg:astar}), with the same path
following and LiDAR safety check as the frontier baseline.
The true free area of the room is not known on the real car, so the coverage and time inputs, and the rule for when to stop, use an assumed floor area (23\,m$^2$).

\subsection{LLM agent}
\label{sec:llm}
For the LLM agent, the car is exposed through a small HTTP/JSON interface (\texttt{car\_agent.py}): the
agent can read the robot pose, the current LiDAR scan and the SLAM map as text, and can send
\texttt{move}, \texttt{turn}, \texttt{goto} and \texttt{stop} commands. The LLM only decides which
command to send next; path following and the LiDAR safety check are still done by my own code. In the
experiments, the agent was Claude Opus 5.5, which explored the room by calling this interface step by
step until it judged the map to be complete.

\subsection{VOC survey}
\label{sec:voc}
The VOC survey runs after exploration, on the finished map. Survey points are placed on a 1\,m grid
over the free space, skipping points closer than 0.3\,m to an obstacle, and the visit order is found
with Dijkstra route distances on the map followed by a nearest-neighbor tour improved by 2-opt. At
each point the car stops, waits until the SGP40 reading is steady (at most 30\,s), and then records
for 10\,s; the value of the point is the median of these raw readings. The sensor drift is removed
using a reference measurement at the start point before and after the survey, and each point is
reported as its VOC rise relative to the cleanest 10\,\% of the points.

\section{Experimental Setup}
\label{sec:setup}

\paragraph{Simulation.}
The RL planner and the frontier baseline are evaluated on 50 procedurally generated held-out test maps
that are never used for training (single rooms, apartments, offices, L-shaped homes and halls).
Each method runs once per map with the same simulator, LiDAR model and path planner. An episode ends when 95\,\% of the free space has been observed or when the time
limit is reached.

\paragraph{Real car in a real room.}
All three methods explore the same room ($\approx 23$\,m$^2$) from the same start pose. The car,
firmware and SLAM settings are the same for all methods; only the exploration method differs. I report the time until the method stops and the length of the driven
route.

\section{Results}
\label{sec:results}

\subsection{Simulation}
Table~\ref{tab:sim} compares the RL planner with the frontier baseline on the 50 test maps.
On the maps that both methods explore, the RL planner is clearly faster: it observes 90\,\% of the
free space in $226.4$\,s on average versus $302.8$\,s for the frontier baseline, and 95\,\% in
$188.5$\,s versus $252.2$\,s. Compared map by map, the RL planner reaches 90\,\% faster on 37 of
the 46 maps, with a median time ratio of $0.65$, i.e.\ about one third less time. The large standard
deviations mainly come from the very different map sizes.

The RL planner is, however, less reliable. It reaches 95\,\% coverage on 39 of 50 maps, against 47
for the frontier baseline, and its final coverage is slightly lower ($0.948$ vs.\ $0.961$). Most of the
failures are offices, L-shaped homes and halls. The evaluated checkpoint was trained for
921{,}600 steps and is still in the second curriculum stage, so it has never seen these layouts.

\begin{table}[t]
  \centering
  \caption{Simulation results on the 50 held-out test maps. Mean $\pm$ standard deviation.
    $t_{90}$ / $t_{95}$: time to observe 90\,\% / 95\,\% of the free space.}
  \label{tab:sim}
  \begin{threeparttable}
    \begin{tabular}{lcc}
      \toprule
      Metric & RL planner (PPO) & Frontier baseline \\
      \midrule
      Final coverage                         & $0.948 \pm 0.051$ & $\mathbf{0.961 \pm 0.022}$ \\
      Maps reaching 90\,\%                   & 47 / 50 & \textbf{49 / 50} \\
      Maps reaching 95\,\%                   & 39 / 50 & \textbf{47 / 50} \\
      $t_{90}$ (s)\tnote{a}                  & $\mathbf{226.4 \pm 291.1}$ & $302.8 \pm 288.7$ \\
      $t_{95}$ (s)\tnote{b}                  & $\mathbf{188.5 \pm 167.9}$ & $252.2 \pm 196.8$ \\
      Time ratio RL / frontier ($t_{90}$, median)\tnote{a} & \textbf{0.65} & -- \\
      \bottomrule
    \end{tabular}
    \begin{tablenotes}\footnotesize
      \item[a] On the 46 maps where both methods reach 90\,\%.
      \item[b] On the 39 maps where both methods reach 95\,\%.
    \end{tablenotes}
  \end{threeparttable}
\end{table}

\subsection{Real car in a real room}
\label{sec:real_room}

\begin{figure}[t]
  \centering
  \includegraphics[width=\linewidth]{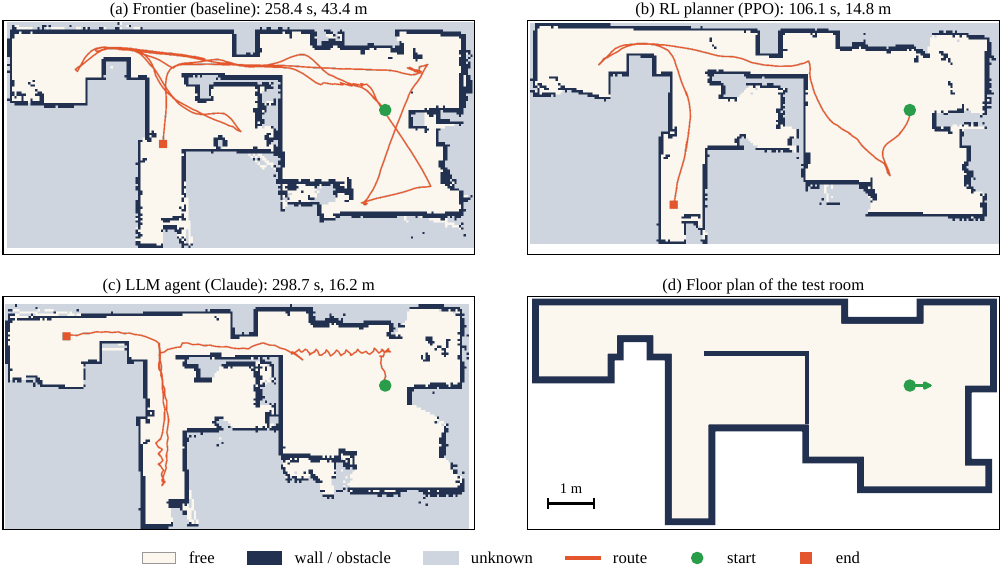}
  \caption{Maps and routes of one real-car run of each method, and the floor plan of the
  test room (d). All runs start at the green dot.}
  \label{fig:routes}
\end{figure}

Table~\ref{tab:real_room} shows the results in the real room, and Figure~\ref{fig:routes} shows the
maps and routes of one run of each method.
The RL planner finished in $115.5$\,s on average, about 37\,\% less time than the frontier baseline ($183.1$\,s), and drove about half the distance ($14.3$\,m vs.\ $28.9$\,m).
The frontier baseline drives a longer route because it often chooses frontiers that add little new area, such as small gaps at wall corners or between pieces of furniture.
It drives to such a goal, finds that the area is already mostly known, and then has to turn back for the next frontier.
The LLM agent needed $298.7$\,s in total, but the car was moving for only $126.7$\,s of it, which is close to the RL planner; most of the time was spent reading the text map and deciding
the next command.
Its route ($16.2$\,m) was also short.

These real-car results come from few runs ($n = 2$ for the RL planner and $n = 1$ for the LLM agent) and should be read as a first comparison. In addition, the RL planner uses an assumed room size ($23$\,m$^2$) to estimate its coverage input and to decide when to stop, which the frontier baseline does not need.

\begin{table}[t]
  \centering
  \caption{Exploring the same room ($\approx 23$\,m$^2$) with the real car, from the same start pose.
    Mean $\pm$ standard deviation over $n$ runs.}
  \label{tab:real_room}
  \begin{threeparttable}
    \begin{tabular}{lccc}
      \toprule
      Method & $n$ & Time (s) & Route (m) \\
      \midrule
      Frontier baseline               & 8 & $183.1 \pm 33.3$ & $28.9 \pm 6.4$ \\
      RL planner (PPO)\tnote{a}        & 2 & $\mathbf{115.5 \pm 13.3}$ & $\mathbf{14.3 \pm 0.7}$ \\
      LLM agent (Claude)\tnote{b}      & 1 & $298.7$ ($126.7$) & $16.2$ \\
      \bottomrule
    \end{tabular}
    \begin{tablenotes}\footnotesize
      \item[a] One of the two runs was stopped by hand after the map was complete.
      \item[b] Total time includes the LLM's thinking time; time spent moving in parentheses.
    \end{tablenotes}
  \end{threeparttable}
\end{table}

\subsection{VOC survey of the test room}
\label{sec:voc_survey}

Figure~\ref{fig:teaser}(b) shows the VOC survey of the test room. The car measured 25 points and skipped 4 that were too close to furniture legs. 
After removing the sensor drift, the VOC level was clearly higher in the left and middle parts of the room, with the largest rise (+197 SGP40 raw ticks) in the middle area, while the large room on the right was the cleanest.
A single fixed sensor would miss this difference, which shows the value of measuring the air at many points with a mobile robot.

\section{Limitations and Future Work}
\label{sec:limitations}
First, the car can still get stuck: its LiDAR cannot see obstacles lower than itself, such as cables,
and fast turns smear the scans. Adding sensors, such as a bumper or a depth camera, would be more
reliable than more special cases in software. Second, the RL planner uses the coverage and time
fraction as inputs, which require the true room area; an asymmetric actor-critic, where only the
critic sees them, would remove this dependence. Third, the checkpoint has not finished the
curriculum, and the real-car comparison has only a few runs, so longer training and more test rooms
are needed for a firm conclusion.

\section{Conclusion}
\label{sec:conclusion}
I built a low-cost robot car that maps a room with a 2D LiDAR and measures the VOC level across the
room. The firmware on the ESP32-S3 only drives the motors and streams the sensor data, while ROS~2
on the PC builds the map and decides where to go. On this system, I compared three exploration
methods in the same room from the same start pose. The frontier baseline needed 183\,s on average,
the RL planner trained with PPO was the fastest at 115\,s, and the LLM agent (Claude) needed 299\,s,
most of which was spent thinking rather than driving. In simulation, the RL planner was also faster
than the frontier baseline on most maps, but it failed more often on layouts it had not been trained
on. These results show that a learned planner, trained only in a simple simulator, can transfer to a
real car and explore faster than a hand-designed rule.


\bibliographystyle{plainnat}
\bibliography{references}

\appendix
\section{Training settings}
\label{app:settings}
Table~\ref{tab:settings} lists all settings used to train the RL planner.

\begin{table}[h!]
  \centering
  \caption{Training settings of the RL planner.}
  \label{tab:settings}
  \small
  \setlength{\tabcolsep}{4pt}
  \begin{tabular}{@{}ll@{\hspace{1.5em}}ll@{}}
    \toprule
    \multicolumn{2}{c}{Environment} & \multicolumn{2}{c}{PPO} \\
    \cmidrule(r){1-2}\cmidrule(l){3-4}
    Observation      & 5 map channels + 4 scalars          & Parallel environments     & 32 \\
    Action           & goal cell on $128\times128$ map     & Steps per env per update  & 64 \\
    RL step          & drive to the goal, $\le 10$\,s      & Batch size                & 2{,}048 \\
    Reward           & $-\Delta t + k(\gamma^{\Delta t}c' - c)$ & Epochs / minibatch   & 4 / 64 \\
    Shaping weight $k$ & 100                               & Optimizer / learning rate & Adam / $3\times10^{-4}$ \\
    Discount $\gamma$ & 0.995 per second                   & Clip $\epsilon$           & 0.2 \\
    Termination      & 95\,\% of free space observed       & GAE $\lambda$             & 0.95 \\
    Time limit       & 120\,s + 8\,s per m$^2$             & Entropy / value coef.     & 0.01 / 0.5 \\
    Maps             & new procedural map per episode      & Grad-norm clip / target KL & 0.5 / 0.03 \\
    Curriculum       & room $\to$ + apartment $\to$ all    & Network                   & U-Net, 3.5\,M parameters \\
                     & (switch at 0.3\,M and 1\,M steps)   & Training steps            & 921{,}600 (450 updates) \\
    \bottomrule
  \end{tabular}
\end{table}

\end{document}